\documentclass[conference]{IEEEtran}
\usepackage{times}

\usepackage[numbers,sort&compress]{natbib}
\usepackage{multicol}
\usepackage[bookmarks=true]{hyperref}
\usepackage{booktabs}
\usepackage{multirow}
\usepackage{capt-of}
\usepackage{graphicx}
\usepackage{amsmath,amssymb}
\usepackage{xcolor}
\usepackage[normalem]{ulem}
\usepackage{microtype}
\usepackage{placeins}
\newcommand{\deltext}[1]{}       
\let\oldcite\cite
\renewcommand{\cite}[1]{\mbox{\oldcite{#1}}}

\begin{document}

\title{Navigate By Abstraction: Learning Accurate Quadruped Navigation on Rough Terrain}

\author{\IEEEauthorblockN{Yuanjie Lu$^{1}$, Dongqi Han$^{2}$, Zhenyu Hou$^{1}$, Dongsheng Li$^{2}$, Chengzhi Mao$^{3}$, and Xuesu Xiao$^{1}$}
\IEEEauthorblockA{$^{1}$George Mason University \quad $^{2}$Microsoft Research Asia \quad $^{3}$Rutgers University}}

\twocolumn[{%
  \renewcommand\twocolumn[1][]{#1}%
  \maketitle
  \begin{center}
  \vspace{-15pt}
    \includegraphics[width=\textwidth]{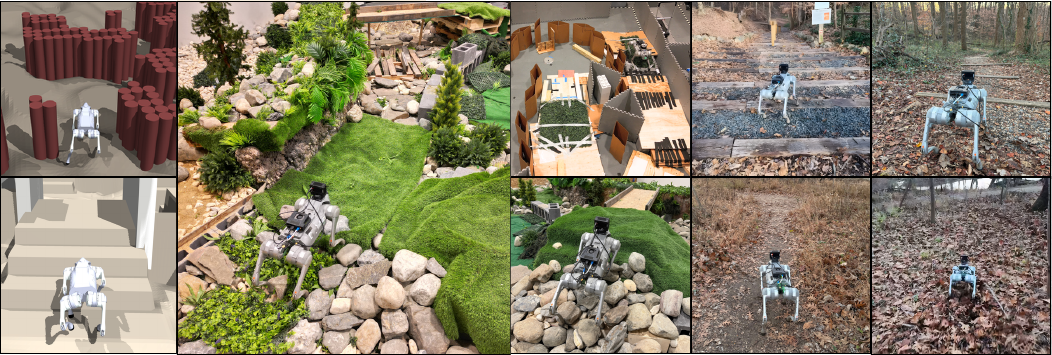}
    \vspace{-21pt}
    \captionof{figure}{Demonstration of NBA for quadruped navigation. NBA learns how the robot moves and which body parts may collide under a given locomotion policy, enabling standard planners to navigate a Unitree Go2 safely through rough, constrained terrain in simulation (left) and indoor real-world scenes (middle), and across outdoor real-world terrain (right). Project page: \url{https://navigate-by-abstraction.github.io/nba-official-website/}}
    \label{fig:teaser}
  \end{center}
  \vspace{-8pt}
}]

\begin{abstract}

Autonomous quadruped navigation over rough terrain has primarily focused on relatively open spaces, whereas navigation on such terrain in highly constrained environments remains largely unexplored. Existing methods typically assume the robot moves as commanded and approximate its shape with fixed geometric primitives, overlooking terrain-induced motion deviations and leg configurations, which are tolerable in open spaces but risk collisions in tight spaces. To fill this gap, we present Navigate By Abstraction (NBA), the first method for accurate quadruped navigation over rough terrain in highly constrained environments. NBA learns a whole-body abstraction of the robot under a given locomotion policy: a dynamics component predicts the base pose and joint angles with a terrain-conditioned recurrent graph neural network, and a geometric component reconstructs the robot's shape from these predictions and restricts fine collision checks to the highest-risk body parts. Since learned abstractions are often specific to the underlying locomotion policy, a hypernetwork conditioned on a pretrained foundation model generates them for new policies in a few-shot or zero-shot manner. We hypothesize that terrain-conditioned whole-body prediction and selective collision checking enable accurate real-time navigation, and that navigation systems using our few-shot generated abstractions outperform baselines with those derived from the full data of a target policy. In preliminary simulations, NBA reduces position prediction error by 32\% and collision rate by 55\%, and improves the navigation score by 16\% over the strongest baseline. Real-world experiments on the Unitree Go2 further show that NBA reduces position-prediction error by 21\% and improves navigation performance.

\end{abstract}

\IEEEpeerreviewmaketitle

\section{Introduction}
\label{sec:Intro}

Quadruped robots are highly redundant locomotors that can adapt their whole-body configuration to traverse diverse rough terrain~\cite{lee2020learning, miki2022learning}. Autonomous navigation over such terrain, however, has been studied mainly in relatively open space and remains largely unexplored in highly constrained environments. On rough terrain, varying contact conditions cause strongly nonlinear behavior and path deviations, which have limited impact in open space but can easily lead to collisions in tight spaces. A full-order physics-based model could, in principle, resolve every degree of freedom and foot contact for accurate navigation, but it is too computationally expensive for real-time planning. Navigation systems therefore rely on what we define as abstraction: a strategy that deliberately simplifies the robot's embodiment, its environment, and the decision process, retaining only decision-relevant details and trading fidelity for computational efficiency.

Abstraction is already pervasive in quadruped navigation systems: the locomotion policy translates planner velocity commands into joint actions; the planner uses kinematic motion models that assume the robot moves as commanded within a hand-tuned safety margin; and it relies on fixed geometric primitives for collision checking. This pipeline works well in open space but often breaks down in more demanding conditions: kinematic motion models yield inaccurate predictions on rough terrain, and primitive shapes (e.g., bounding boxes) can be too conservative or too aggressive in tight spaces when they ignore torso orientation and leg configurations. The planner therefore requires an abstraction that captures terrain-dependent motion and configuration-dependent shape while remaining efficient enough to run onboard.

To this end, we present Navigate By Abstraction (NBA), an efficient learned whole-body abstraction that models both motion and shape using dynamics and geometric components, enabling accurate quadruped navigation (Fig.~\ref{fig:teaser}). The dynamics component predicts future states with a recurrent graph neural network (GNN) that encodes the base--joint coupling and autoregressively rolls out the base pose and joint angles along each candidate trajectory, querying the terrain at every predicted state. Built on this network, a clearance head steers the robot away from hazards by setting each body part's required clearance from the prediction error, and a recovery head generates escape motions when the robot is trapped. The geometric component represents the robot's shape by placing rigid body parts along the predicted trajectories via forward kinematics, checks only the highest-risk parts with high precision via a learned selector, and filters out velocity commands predicted to cause collisions via a learned safety filter. As a result, NBA's comprehensive whole-body architecture captures real-world deviations from commanded motion and critical collision-checking points, and its standard state-and-collision interface enables integration with planners spanning sampling and trajectory optimization. 

Since learned abstractions are often specific to the underlying locomotion policy, we further propose a generalizable abstraction in which a hypernetwork conditioned on a pretrained foundation model generates abstractions for unseen policies in a few-shot or zero-shot manner. We hypothesize that (i) predicting terrain-conditioned joint angles with base pose improves both motion prediction and collision checking in constrained spaces, (ii) checking only the highest-risk body parts matches whole-body checking in accuracy at a cost affordable for real-time planning, and (iii) navigation systems using our abstractions few-shot generated across policies outperform the strongest baseline with those derived from the full data of a target policy. The main contributions are:
\begin{itemize}
    \item The first method for accurate quadruped navigation over rough terrain in highly constrained environments, enabled by a learned whole-body abstraction.
    \item A foundation-model-conditioned hypernetwork that generates fine-tuned whole-body abstractions for variants of seen locomotion policies and unseen ones in a few-shot or zero-shot manner.
    \item Improved navigation performance over the strongest baseline and integration with multiple planners spanning sampling and trajectory optimization, validated in simulation and on a physical quadruped.
\end{itemize}

\section{Related Work}
\label{sec:relatedwork}

We review common abstractions of the robot's motion and shape, which correspond to our dynamics and geometric components, and prior work on generalizing learned models.

\subsection{Dynamics Abstraction}
Quadruped navigation typically relies on kinematic models that assume ideal command tracking~\cite{truong2022rethinking}, or scores trajectories using learned traversability costs~\cite{frey2023fast} that rate terrain rather than predict motion. Because varying contacts and policy behaviors complicate dynamics learning, most learned models~\cite{kim2022learning,taouil2023blackbox} remain limited to flat ground without terrain input. Although the perceptive forward dynamics model (FDM)~\cite{roth2025learned} accounts for rough terrain, it predicts only $\mathrm{SE}(2)$ base poses and uses learned failure risks instead of explicit collision checks, which are insufficient in tight spaces. Furthermore, its fixed-horizon prediction at coarse time steps leaves inter-step motion unresolved and requires retraining to change the horizon. Instead, our dynamics component autoregressively predicts 3D base poses and joint angles at a fine time step, supporting dense whole-body collision checks and variable horizons without retraining.

\subsection{Geometry Abstraction}
Quadruped planners often use fixed base-anchored primitives, e.g., bounding boxes~\cite{wellhausen2023artplanner,liao2023walking}, risking overly conservative paths or missed leg collisions in tight spaces. Locomotion policies~\cite{miki2024learning} traverse confined rough terrain but offer no explicit shape model for planners, while whole-body planners~\cite{buchanan2021perceptive} are restricted to short horizons by computational cost. Closest to ours, Kulkarni et al.~\cite{kulkarni2025learning} predict joint angles solely from proprioception, limiting them to flat ground. Our geometric component extends whole-body shape modeling to rough terrain using terrain-conditioned joint predictions and selectively checks high-risk parts for real-time collision avoidance.

\begin{figure*}[t]
  \centering
  \includegraphics[width=1\textwidth]{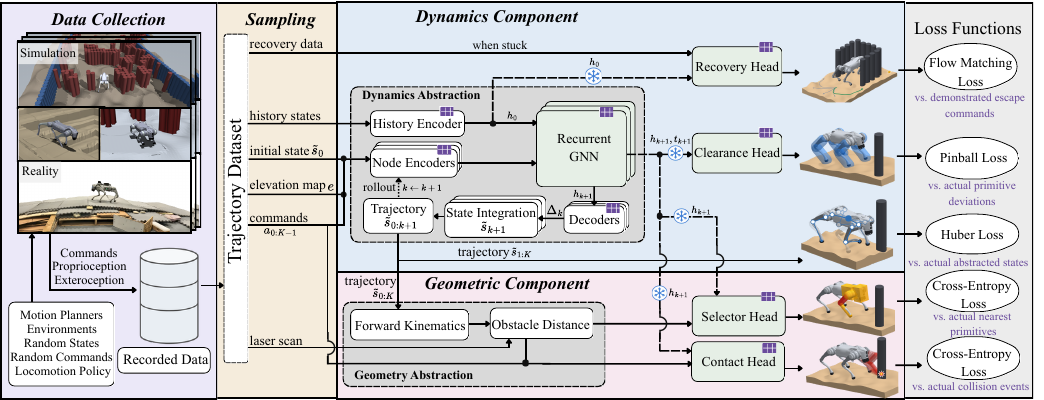}
  \vspace{-20pt}
  \caption{Training pipeline of NBA. A recurrent GNN rolls out abstracted states from simulated and real trajectories, and a geometric component checks collisions via forward kinematics; four heads handle recovery, clearance, primitive selection, and contact. Purple icons mark learnable modules; snowflakes mark features whose gradients do not flow back from the heads to the GNN.}
  \label{fig:training}
  \vspace{-16pt}
\end{figure*}

\subsection{Generalizable Abstraction}
Prior work on generalization primarily addresses robot or environmental variations: locomotion policies adapt to terrain and payload~\cite{kumar2021rma} or transfer across morphologies~\cite{shafiee2024manyquadrupeds}, while dynamics models adapt to hardware damage via meta-learning~\cite{kaushik2020famle} or to environment properties via hypernetworks~\cite{xian2021hyperdynamics}. However, none of these models addresses changes in the locomotion policy itself. Instead, our approach learns across policies to generate abstractions for variable horizons and new or fine-tuned policies in a few-shot or zero-shot manner.
\section{Preliminaries}
\label{sec:pre}

This section formulates the navigation problem and introduces the abstractions on which NBA builds.

\subsection{Problem Formulation}
In the workspace $\mathcal{W}=\mathbb{R}^3$ with obstacles $\mathcal{W}_{\mathrm{obs}}\subset\mathcal{W}$, we represent the robot as $\langle\mathcal{S},\mathcal{U},f,\mathcal{R}\rangle$. The state space $\mathcal{S}=\mathcal{S}_{\mathrm{free}}\cup\mathcal{S}_{\mathrm{obs}}$ partitions free and colliding states, where each full state $s\in\mathcal{S}$ includes all quantities that determine future motion, such as the base, joint, contact, and terrain states. Low-level joint controls $u\in\mathcal{U}\subset\mathbb{R}^M$ evolve the physical dynamics $f$ over control steps $t$ as
\begin{equation}
s_{t+1}=f(s_t,u_t).
\nonumber
\end{equation}
The shape $\mathcal{R}$ maps each state $s$ to the whole-body volume $\mathcal{R}(s)\subset\mathcal{W}$ occupied by the robot, and the colliding states are 
\begin{equation}
\mathcal{S}_{\mathrm{obs}}=\{s\in\mathcal{S}\mid\mathcal{R}(s)\cap\mathcal{W}_{\mathrm{obs}}\neq\varnothing\}.
\nonumber
\end{equation}
Given the initial state $s_0$ and a goal region $\mathcal{G}\subset\mathcal{S}$, navigation seeks $\{u_t\}_{t=0}^{T-1}$ reaching $\mathcal{G}$ while keeping $\{s_t\}_{t=0}^{T}\subset\mathcal{S}_{\mathrm{free}}$. Because $s$ is only partially observable, leaving $f$ unknown, and exact prediction is too costly for real-time planning, navigation systems adopt abstractions of the robot's motion and shape as well as of the planning problem.

\subsection{Abstracting the Motion}
The planner operates on abstracted states $\tilde{s}=\phi(s)\in\tilde{\mathcal{S}}$ (e.g., base pose, joint angles, and their velocities) and outputs abstracted velocity commands $a\in\mathcal{A}$, which a locomotion policy $\pi$ tracks. For policy $\pi$, a dynamics abstraction $F_\pi$ approximates motion over planning steps $\tau$, which are coarser than control steps:
\begin{equation}\label{eq:dyn_abs}
\tilde{s}_{\tau+1}=F_\pi(\tilde{s}_\tau,a_\tau,e_\tau),
\end{equation}
where $e_\tau$ denotes the external factors acting on the robot, such as the terrain beneath it. A rollout of $F_\pi$ over $K$ planning steps, indexed by $k$, starts from the onboard estimate $\tilde{s}_0$ of the current abstracted state and feeds each predicted state back as the next input. Note that a learned $F_\pi$ is specific to the policy that generated its training data, as different policies execute the same abstracted action differently, and becomes outdated once that policy is fine-tuned or replaced.

\subsection{Abstracting the Shape}
A geometry abstraction approximates $\mathcal{R}(s)$ with $N$ primitives $\tilde{\mathcal{R}}_n(\tilde{s})$, each padded by a margin $\mathcal{B}_n$ (possibly varying along the rollout) to absorb modeling and prediction errors. This yields the abstracted colliding states $\tilde{\mathcal{S}}_{\mathrm{obs}}=\bigcup_{n=1}^{N}\{\tilde{s}\in\tilde{\mathcal{S}}\mid(\tilde{\mathcal{R}}_n(\tilde{s})\oplus\mathcal{B}_n)\cap\mathcal{W}_{\mathrm{obs}}\neq\varnothing\}$,
where $\oplus$ is the Minkowski sum. A larger $N$ tightens the approximation in tight spaces but raises the cost of collision checking.

\subsection{Abstracting the Planning Problem}
To limit the cost of long-horizon prediction and collision checking, a global planner computes a coarse path to $\mathcal{G}$ and provides a local goal $g_\tau$ along it, and the local planner finds abstracted actions $\{a_k\}_{k=0}^{K-1}$ that keep $\{\tilde{s}_k\}_{k=1}^{K}$ outside $\tilde{\mathcal{S}}_{\mathrm{obs}}$ and minimize a cost $J_\tau$ that measures, e.g., progress toward $g_\tau$ and control effort. The first action $a_0$ is sent to $\pi$, and the problem is re-solved at the next planning step, either by sampling or by trajectory optimization.

\section{Methodology}
\label{sec:met}
This section presents NBA, which instantiates the abstractions with dynamics and geometric components, integrates them with planners, and extends them to a generalizable abstraction.

\subsection{Data Collection}
The training data are trajectories of the locomotion policy $\pi$ recorded from random starting positions in varied environments (Fig.~\ref{fig:training}, left), mostly in simulation and partly in the real world, with $\pi$ driven by random commands or by motion planners toward random goals. Each trajectory records the proprioception, exteroception, and commands, together with the actual states and contacts as labels.

\begin{figure*}[t]
  \centering
    \includegraphics[width=\textwidth]{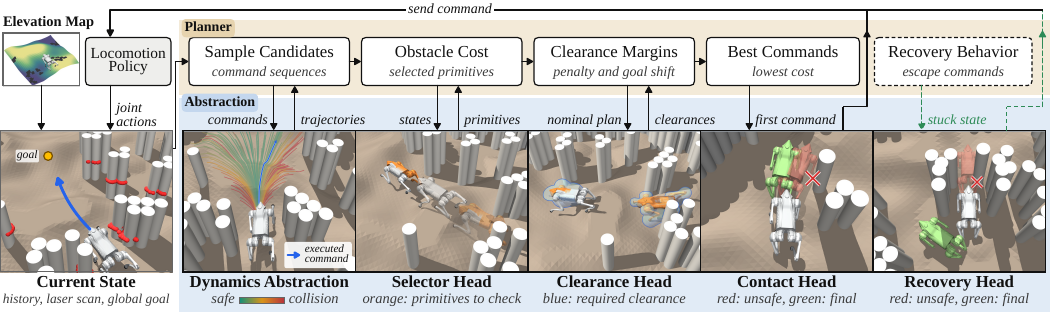}
    \vspace{-18pt}
    \caption{Deployment of NBA with a sampling-based planner. Candidate command sequences are rolled out by the dynamics abstraction and scored using the primitives from the selector head and the margins from the clearance head; the contact head checks the first command before execution, and the recovery head issues escape commands when the robot is stuck.}
  \label{fig:deploy}
  \vspace{-17pt}
\end{figure*}

\subsection{Dynamics Component}
\label{sec:dyn}
The dynamics component (Fig.~\ref{fig:training}, top middle) comprises a dynamics abstraction, a clearance head, and a recovery head, where the two heads are trained on the hidden states of the frozen dynamics abstraction.

\subsubsection{Dynamics Abstraction}
The abstracted state $\tilde{s}$ comprises the base pose, base velocity, joint angles, and joint velocities; the action $a$ commands the forward, lateral, and yaw velocities of the base; and the external factor $e$ is the elevation map around the base and beneath the feet. A history encoder built from gated recurrent units (GRUs)~\cite{cho2014learning} compresses the past states and commands into the initial hidden state $h_0$ of a recurrent graph neural network (GNN), which has a node for the base and each of the $M$ joints, edges along the links, and a whole-body global state with its own GRU. At each step $k$, node encoders embed $\tilde{s}_k$, $a_k$, and $e$; messages along the links are modulated by the global state via FiLM~\cite{perez2018film}, and node-wise GRUs update the node states, which together with the global state form $h_{k+1}$. Decoders map the node states to the changes $\Delta_k$ in the base and joint velocities, from which state integration produces $\tilde{s}_{k+1}$. Repeating this update for $K$ steps yields $\{\tilde{s}_k\}_{k=0}^{K}$. During training, the trajectory is predicted under the recorded commands, and the Huber loss between $\{\tilde{s}_k\}_{k=1}^{K}$ and the actual abstracted states $\{\phi(s_k)\}_{k=1}^{K}$ is backpropagated through all $K$ steps.

\subsubsection{Clearance Head}
The clearance head is a multilayer perceptron (MLP) that sets the margin of each primitive to absorb the pose errors of $F_\pi$. From $h_k$ and the time $t_k$ elapsed since the start of the prediction, it predicts a raw radius $\hat{\delta}_{n,k}$ for how far primitive $n$ at the actual state may extend beyond its placement at $\tilde{s}_k$. The head is trained with a pinball loss so that $\hat{\delta}_{n,k}$ estimates an upper quantile of this extension. Conformal calibration~\cite{angelopoulos2023conformal} on held-out trajectories then scales it by a factor $c$ to $\delta_{n,k}=c\,\hat{\delta}_{n,k}$, which targets a specified coverage of the actual extension and serves as the margin $\mathcal{B}_{n,k}$.

\subsubsection{Recovery Head}
The recovery head is an MLP-based conditional flow-matching model~\cite{lipman2023flow} that generates escape commands via a learned velocity field, conditioned on $h_0$ and the recovery data, namely the surrounding obstacles from the laser scan, the global path, and the goal $\mathcal{G}$. It is trained on the commands that a hand-designed recovery behavior selects to move the robot into open space.

\subsection{Geometric Component}
\label{sec:geo}
The geometric component (Fig.~\ref{fig:training}, bottom middle) comprises a geometry abstraction and two heads likewise trained on the frozen hidden states: a selector head and a contact head.

\subsubsection{Geometry Abstraction}
Given the trajectory $\{\tilde{s}_k\}_{k=0}^{K}$ and the obstacle points from the laser scan, the geometry abstraction computes the 3D poses of all body parts along the trajectory via forward kinematics and represents the robot with $N$ primitives, typically boxes for the base, a sphere for the head, and capsules for the leg links, whose distances to the obstacle points are measured in 3D. Because each primitive fully encloses its body part, the margin $\delta_{n,k}$ only needs to absorb the pose errors of $F_\pi$. Each body part can be further decomposed into finer primitives for higher precision, so a larger $N$ makes collision checking finer at a higher computational cost, while $N=1$ reduces the robot to a single bounding box. The geometry abstraction also provides the selector and contact heads with the obstacle distances of all primitives at $\tilde{s}_0$, the obstacle points, and the predicted base poses.

\subsubsection{Selector Head}
The selector head is an MLP that predicts, from $h_k$ and the geometric inputs, which primitives are among the closest to obstacles at each predicted state $\tilde{s}_k$ of the candidate trajectories, restricting fine collision checks to these primitives so that the computational cost remains affordable across many candidates. It is trained with a binary cross-entropy loss against labels marking all primitives whose obstacle distances are near the minimum at each step of the recorded trajectories.

\subsubsection{Contact Head}
The contact head is an MLP that serves as a safety filter for the command to be issued. Along a short rollout of $F_\pi$ under this command, it predicts the probability of contact from $h_k$, the command, and the primitive distances from the geometry abstraction. When this probability is high, e.g., for commands that turn too sharply or move too fast near obstacles, the command is replaced by the lowest-cost one among its slowed, sidestepped, or turned variants. It is trained with a weighted binary cross-entropy loss against per-step labels indicating whether the robot actually contacted an obstacle along the recorded trajectories.

\subsection{Integration with Planners}
Fig.~\ref{fig:deploy} shows the NBA pipeline with a sampling-based planner. At each planning step, (i) the planner samples candidate command sequences; (ii) the dynamics abstraction $F_\pi$ rolls out each candidate from the current state; (iii) the obstacle distances of the primitives chosen by the selector head form the obstacle term of $J_\tau$; (iv) the clearances $\delta_{n,k}$ from the clearance head, computed once along the planner's current plan, penalize obstacle distances below them, relaxing $\tilde{s}_k\notin\tilde{\mathcal{S}}_{\mathrm{obs}}$ into a soft cost, and shift the local goal $g_\tau$ away from obstacles; and (v) the contact head filters the first command of the lowest-cost sequence before it is sent to $\pi$. When the robot is stuck, the planner's recovery behavior takes over, and the recovery head generates its escape commands. For trajectory optimization planners, whose optimizers remain unchanged, the dynamics abstraction rolls out the commands tracking each optimized trajectory, and the same obstacle and clearance terms select among the trajectories when the planner produces several, or trigger a re-optimization with a larger clearance when a collision is predicted; the contact head then filters the first command of the final trajectory.

\begin{figure}[t]
  \centering
  \includegraphics[width=\columnwidth]{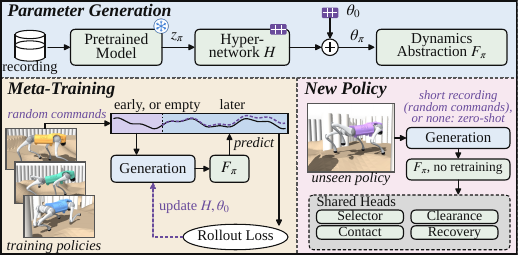}
  \vspace{-18pt}
  \caption{Generalizable abstraction. A hypernetwork generates the dynamics abstraction from a policy recording, enabling new policies without retraining.}
  \label{fig:generlizable}
  \vspace{-15pt}
\end{figure}

\begin{figure}[t]
  \centering
  \vspace{8pt}
  \includegraphics[width=1\columnwidth]{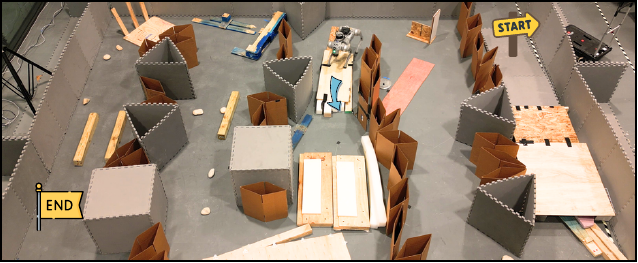}
  \vspace{-20pt}
    \caption{Real-world test course; the robot navigates from START to END.}
  \label{fig:real}
  \vspace{-18pt}
\end{figure}

\subsection{Generalizable Abstraction}
\label{sec:gen}
To avoid retraining $F_\pi$ whenever the policy changes, the generalizable abstraction generates $F_\pi$ from a recording of the policy's proprioception and commands under random commands (Fig.~\ref{fig:generlizable}). A frozen pretrained foundation model, Qwen3.5-4B~\cite{qwen2026qwen35} adapted with LoRA~\cite{hu2022lora} to predict the future states of many policies, encodes the recording into a policy summary $z_\pi$, from which a hypernetwork $H$~\cite{ha2017hypernetworks} generates the parameters of $F_\pi$ as $\theta_\pi=\theta_0+H(z_\pi)$,
where $\theta_0$ is a learned base shared by all policies. $H$ and $\theta_0$ are meta-trained across the training policies: $F_\pi$ generated from an early, possibly empty, segment of each recording predicts the later segments, and its rollout loss updates both. A short recording thus yields $F_\pi$ for a new or fine-tuned policy without retraining, and an empty recording yields a zero-shot abstraction; a single set of heads, trained across policies, serves all policies.
\section{Preliminary Experiments}
\label{sec:exp}

\begin{table}[t]
\centering
\caption{Navigation Performance in 100 Simulated BARN Test Environments and Two Simulated Scenes}
 \vspace{-7pt}
\label{tab:results}
\footnotesize
\setlength{\tabcolsep}{1pt}
\begin{tabular*}{\columnwidth}{@{\extracolsep{\fill}}llcccccccc@{}}
\toprule
& & & \multicolumn{3}{c}{Rate (\%)} & \multicolumn{4}{c}{BARN score by tier} \\
\cmidrule(lr){4-6}\cmidrule(lr){7-10}
& Model & Score & SR & CR & TR & easy & med. & hard & ext. \\
\midrule
\multicolumn{10}{l}{\textit{(a) BARN, different policies with the DDP planner}} \\
\multirow{3}{*}{CTS} & Kul. & 0.860 & 87.5 & 12.1 & 00.4 & 0.952 & 0.916 & 0.867 & 0.701 \\
 & FDM & 0.885 & 91.3 & 08.3 & \textbf{00.3} & 0.951 & 0.926 & 0.914 & 0.748 \\
 & NBA & \textbf{0.960} & \textbf{96.8} & \textbf{02.7} & 00.5 & \textbf{0.978} & \textbf{0.990} & \textbf{0.959} & \textbf{0.912} \\
\cmidrule(lr){1-10}
\multirow{3}{*}{Dream} & Kul. & 0.771 & 78.1 & 21.8 & \textbf{00.2} & 0.871 & 0.852 & 0.793 & 0.568 \\
 & FDM & 0.864 & 88.7 & 10.7 & 00.7 & 0.953 & 0.912 & 0.879 & 0.710 \\
 & NBA & \textbf{0.941} & \textbf{95.0} & \textbf{04.8} & \textbf{00.2} & \textbf{0.975} & \textbf{0.961} & \textbf{0.949} & \textbf{0.880} \\
\midrule
\multicolumn{10}{l}{\textit{(b) BARN, different planners with both policies}} \\
\multirow{2}{*}{MPPI} & FDM & 0.880 & 90.4 & 05.4 & 04.2 & 0.951 & 0.938 & 0.911 & 0.722 \\
 & NBA & \textbf{0.931} & \textbf{96.4} & \textbf{01.2} & \textbf{02.5} & \textbf{0.963} & \textbf{0.955} & \textbf{0.971} & \textbf{0.837} \\
\cmidrule(lr){1-10}
\multirow{2}{*}{EGO} & FDM & 0.723 & 74.3 & 24.0 & 01.7 & 0.840 & 0.797 & 0.760 & 0.495 \\
 & NBA & \textbf{0.815} & \textbf{87.9} & \textbf{10.9} & \textbf{01.3} & \textbf{0.886} & \textbf{0.895} & \textbf{0.837} & \textbf{0.640} \\
\midrule
\multicolumn{10}{l}{\textit{(c) Challenging scenes, both policies with the DDP planner}} \\
\multirow{2}{*}{Stairs} & FDM & 0.609 & 65.7 & 14.8 & 19.5 & 0.925 & 0.607 & 0.519 & 0.386 \\
 & NBA & \textbf{0.745} & \textbf{79.3} & \textbf{08.5} & \textbf{12.2} & \textbf{0.965} & \textbf{0.762} & \textbf{0.709} & \textbf{0.543} \\
\cmidrule(lr){1-10}
\multirow{2}{*}{Corridor} & FDM & 0.493 & 64.5 & 28.5 & 07.0 & 0.725 & 0.598 & 0.356 & 0.292 \\
 & NBA & \textbf{0.681} & \textbf{76.5} & \textbf{19.5} & \textbf{04.0} & \textbf{0.821} & \textbf{0.735} & \textbf{0.624} & \textbf{0.545} \\
\bottomrule
\end{tabular*}
\par\vspace{2pt}
{\raggedright\scriptsize The BARN score is scaled to a maximum of 1. The robot's maximum speed is 1.5~m/s. (b) and (c) are averaged over MoE-CTS and DreamWaQ. Bold indicates the best result within each group. CTS: MoE-CTS. Dream: DreamWaQ. Kul.: Kulkarni.\par}
 \vspace{-7pt}
\end{table}

\subsection{Experimental Setup}
NBA is evaluated in MuJoCo and on a Unitree Go2 with an onboard Jetson Orin NX and either a Hesai XT16 LiDAR or an Odin1 module. Simulation covers the 100 BARN test environments~\cite{perille2020benchmarking}, each extended with rough terrain at four difficulty tiers, plus stairs and narrow corridors. We currently use two locomotion policies, MoE-CTS~\cite{wu2026toward} and DreamWaQ~\cite{nahrendra2023dreamwaq}, and three planners: Decremental Dynamics Planning (DDP)~\cite{lu2025decremental}, MPPI~\cite{williams2017information}, and EGO-Planner~\cite{zhou2021ego}. The baselines, Kulkarni~\cite{kulkarni2025learning} and FDM~\cite{roth2025learned}, use the same training data and collision checker as NBA; FDM also retains its learned failure risk. We report the BARN score and the success, collision, and timeout rates.

\subsection{Preliminary Results}
Across the six settings in Table~\ref{tab:results}, NBA improves the BARN score by 16\% and reduces the collision rate by 55\% on average over FDM, the strongest baseline, with the largest gain of 38\% in narrow corridors. Relative to FDM, NBA also reduces the 2-s open-loop position prediction error by 32\% in simulation under MoE-CTS and DreamWaQ and by 21\% on the physical Go2. In closed-loop real-world trials (Table~\ref{tab:real}, Fig.~\ref{fig:real}), NBA completes seven of eight runs and the baselines none.

\begin{table}[t]
\centering
\caption{Real-World Navigation on the Unitree Go2}
 \vspace{-7pt}
\label{tab:real}
\footnotesize
\setlength{\tabcolsep}{1pt}
\begin{tabular*}{\columnwidth}{@{\extracolsep{\fill}}lcccccc@{}}
\toprule
& \multicolumn{3}{c}{MoE-CTS} & \multicolumn{3}{c}{DreamWaQ} \\
\cmidrule(lr){2-4}\cmidrule(lr){5-7}
Model & Success & Prog. (\%) & Time (s) & Success & Prog. (\%) & Time (s) \\
\midrule
Kulkarni & 0/4 & 44$\pm$8 & 150 & 0/4 & 23$\pm$5 & 150 \\
FDM & 0/4 & 50$\pm$10 & 150 & 0/4 & 60$\pm$13 & 150 \\
NBA & \textbf{3/4} & \textbf{89$\pm$20} & \textbf{90$\pm$6} & \textbf{4/4} & \textbf{100$\pm$0} & \textbf{78$\pm$8} \\
\bottomrule
\end{tabular*}
\par\vspace{2pt}
{\raggedright\scriptsize Four runs per setting, 150-s limit. Prog.: route completion over all runs. Time: over successful runs (150 if none). Mean $\pm$ std.\par}
\vspace{-17pt}
\end{table}

\subsection{Experiment Plan}
The full evaluation will test the three hypotheses in Sec.~\ref{sec:Intro} using four locomotion policies, five planners, and four constrained scenes: horizontal stairs, vertical stairs, narrow corridors, and ruins. (i) We will report the open-loop prediction errors of the base pose and joint angles, and ablate the dynamics model under the same collision checker. (ii) We will compare the learned failure risk of FDM, a base bounding box, checking all primitives, and the selector head in navigation performance and onboard computation time. (iii) We will evaluate the generalizable abstraction on four held-out policies with recordings of increasing length, from zero-shot to a few minutes, against FDM trained on full data. Finally, we will extend the real-world experiments in Table~\ref{tab:real} to more scenes and to the generalizable abstraction.
\clearpage
\bibliographystyle{unsrtnat}
\bibliography{references}

\end{document}